\pdfoutput=1
\documentclass[10pt,twocolumn,letterpaper]{article}
\usepackage[letterpaper,textwidth=7.16in,columnsep=12pt,top=0.9in,bottom=1in]{geometry}
\usepackage{times}
\usepackage[T1]{fontenc}
\usepackage[numbers,sort]{natbib}
\usepackage{amsmath,amssymb}
\usepackage{booktabs,multirow,array}
\usepackage{graphicx}
\usepackage{xcolor}
\usepackage[font=small,labelfont=bf]{caption}
\usepackage{tikz}
\usetikzlibrary{arrows.meta,positioning,calc,fit,patterns,decorations.pathreplacing,decorations.pathmorphing}
\usepackage{pgfplots}
\pgfplotsset{compat=1.15}
\usepackage[bookmarks=true,colorlinks=true,allcolors=coursdark]{hyperref}

\hypersetup{
  pdftitle={Scalable Simulation of Humanoid Walking on Sand with Learned Contact},
  pdfauthor={Mohammad Amin Nabian, Mohammadmehdi Ataei, Junnosuke Kamohara, Clemens Schwarke,
    Yunrong Guo, Yashraj Narang, Gilles Daviet, Sanjay Choudhry},
  pdfsubject={Robotics},
  pdfkeywords={granular media; contact; surrogate simulation; legged locomotion}
}

\newcommand{\vv}{\mathbf{v}}
\newcommand{\ww}{\mathbf{w}}
\newcommand{\nn}{\mathbf{n}}
\newcommand{\Lim}{\mathcal{L}_\theta}
\newcommand{\dt}{\Delta t}
\newcommand{\ours}{NeSC}

\definecolor{cmpm}{RGB}{30,30,30}
\definecolor{cours}{RGB}{31,94,156}
\definecolor{coursdark}{RGB}{16,52,96}
\definecolor{sand}{RGB}{226,200,150}
\definecolor{sandline}{RGB}{150,115,60}
\definecolor{phred}{RGB}{190,30,45}

\makeatletter
\newcommand{\leadcaption}[1]{\def\@captype{figure}\caption{#1}}
\makeatother

\makeatletter
\renewcommand\section{\@startsection{section}{1}{\z@}{-2.6ex plus -1ex minus -.2ex}{1.2ex plus .2ex}%
  {\normalfont\large\bfseries\raggedright}}
\renewcommand\subsection{\@startsection{subsection}{2}{\z@}{-2.2ex plus -.8ex minus -.2ex}{0.8ex plus .2ex}%
  {\normalfont\normalsize\bfseries\raggedright}}
\makeatother
\renewenvironment{abstract}%
  {\centerline{\normalfont\large\bfseries\abstractname}\vspace{0.8ex}\noindent\ignorespaces}%
  {\par}
\begin{document}

\title{\bfseries Scalable Simulation of Humanoid Walking on Sand\\ with Learned Contact}

\newcommand{\aff}[1]{\textsuperscript{#1}}
\author{Mohammad Amin Nabian\aff{1,*}, Mohammadmehdi Ataei\aff{1}, Junnosuke Kamohara\aff{1,2},\\
    Clemens Schwarke\aff{1,3}, Yunrong Guo\aff{1}, Yashraj Narang\aff{1}, Gilles Daviet\aff{1}, Sanjay Choudhry\aff{1}\\[1.0ex]
    {\normalsize \aff{1}NVIDIA \quad \aff{2}Georgia Institute of Technology \quad \aff{3}ETH Zurich}}

\date{}

\makeatletter
\let\plain@maketitle\@maketitle
\renewcommand{\@maketitle}{\plain@maketitle
  \vspace{-2.5em}\begin{center}\begin{tikzpicture}
\node[anchor=south west, inner sep=0pt] (img) at (0,0)
  {\includegraphics[width=\textwidth]{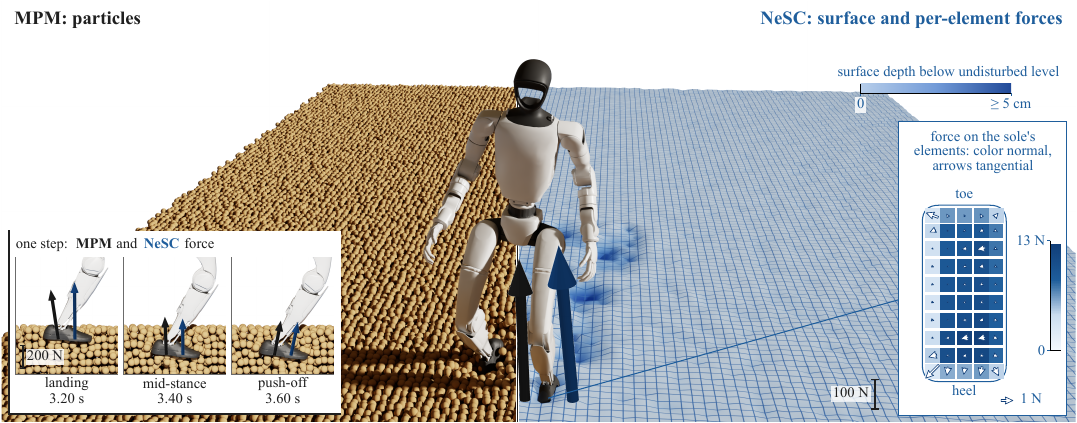}};
\begin{scope}[x={(img.south east)}, y={(img.north west)}]
  \node[anchor=west, inner sep=0pt, font=\scriptsize, text=cmpm] at (0.0136,0.905)
    {22,500 particles per robot; 282 control steps/s on one GPU};
  \node[anchor=east, inner sep=0pt, font=\scriptsize, text=cours] at (0.986,0.905)
    {about 50,000 control steps/s on one GPU};
\end{scope}
\end{tikzpicture}
\leadcaption{A humanoid controlled by a NeSC-trained policy walks on sand in MPM. The blue side shows the MPM surface on a 4 cm grid, colored by depth. Black arrows show MPM forces, and blue arrows show the forces computed by NeSC from the elevation map. The strip compares the forces at three instants. In the inset, color shows the normal force on each sole element and arrows show the tangential force.}
\label{fig:lead}
\end{center}\vspace{4pt}}
\makeatother

\maketitle
\begingroup\renewcommand{\thefootnote}{*}%
\footnotetext{Corresponding author: \texttt{mnabian@nvidia.com}}\endgroup

\begin{abstract}
Training humanoid walking policies on sand requires predicting how yielding terrain changes
foot contact forces. The material point method (MPM) resolves this interaction accurately,
but simulating particles makes policy training expensive. We test whether explicit particles can be replaced during training by the
deforming local sand surface, the geometry of the intruding body, and its recent motion. We
introduce Neural Sand Contact (\ours{}), a learned contact surrogate coupled to a rigid-body
simulator. Trained only on scripted MPM contacts, \ours{} updates a terrain elevation map, predicts for each surface element of
the foot the maximum force the sand can resist in a given direction of motion, and applies
the contact force and torque within these limits that most reduce the foot's kinetic energy
(maximum dissipation). On
held-out MPM contacts with prescribed body motions, \ours{} nearly halves force prediction error
relative to resistive force theory (RFT), a widely used reduced-order model of
granular resistive forces, fitted to MPM contacts (32.1\,\% versus 60.7\,\% normalized RMSE).
Humanoid policies trained with \ours{} on planar sand transfer zero-shot to a full MPM sand
bed across flat, sloped, and unseen uneven terrains without falling, matching policies
trained in local moving-patch MPM in speed tracking (89--96\,\% versus 85--90\,\%
of commanded speed). In three hardware trials, a \ours{}-trained policy walks on
real sand tilted up to 20$^\circ$.
These results suggest that a learned contact model can replace particle simulation for
humanoid walking on sand, and its higher throughput accelerates policy training 60-fold
(120 to 2 GPU-hours).
\end{abstract}

\section{Introduction and Hypothesis}
\label{sec:intro}
Field applications of humanoid robots, from planetary exploration and search and rescue to work in deserts and on construction sites, require walking on sand and other granular ground that yields under each step.
Recent progress in sim-to-real reinforcement learning (RL) has opened up agile and versatile whole-body control for humanoids, but walking on such deformable granular terrain remains an open problem.
A primary bottleneck in training an RL policy for such terrain is that no granular physics model captures both surface deformation and contact forces at the speed of rigid-body simulation.
The material point method (MPM)~\citep{daviet2016semiimplicit,newton2025} resolves deformation and forces, but simulating particles in thousands of parallel environments on a single GPU is infeasible.
To address this, we introduce Neural Sand Contact (\ours{}), a neural surrogate model learned from MPM simulation, and use it to train a humanoid locomotion policy at that scale.

\textbf{Hypothesis:} 
For a humanoid walking on a given sand, the contact forces on it can be estimated from the local sand surface, the geometry of the intruding bodies, and their recent motion, without particles, accurately enough to train walking policies.
We tested this against high-accuracy MPM simulation, then checked whether a \ours{}-trained policy walks on real sand.

To test this hypothesis, we build \ours{}, a contact surrogate that uses only these inputs, coupled to a rigid-body
simulator (Figure~\ref{fig:lead}). 
\ours{} represents the terrain as an elevation map, and models the deformation of the sand surface as flows of sand between adjacent cells. Whatever leaves one cell enters its neighbor, so mass is conserved. 
Following resistive force theory (RFT)~\citep{askari2016intrusion,li2013terradynamics}, each intruding
body (here, each foot) is discretized into surface elements. 
Sand resists a foot much as static friction resists a block. It returns only the force needed to carry the load, up to the largest force it can support before yielding. The load depends on the rest of the robot, whereas that largest force depends only on the sand and on the foot's shape and motion, so we learn it from scripted contacts. A neural network predicts these directional force limits from depth, element geometry, and motion history, and a solver then applies the contact wrench within them that most reduces the body's kinetic energy (maximum dissipation). \ours{} trains solely on scripted MPM contacts (single bodies moved or released in simulated sand, and a suspended humanoid moving its legs), which require no policy rollouts or recorded walks.

We evaluate \ours{} on both contact physics and closed-loop locomotion. 
In held-out MPM recordings, \ours{} reduces force error by nearly a factor of two compared to fitted RFT and reaches an accuracy close to MPM's own run-to-run variation across initial particle seeds. 
When used to train Unitree G1 walking policies on planar sand, \ours{} runs roughly $180\times$
faster per GPU than moving-patch MPM (a local particle patch per robot). 
Across three training seeds, all \ours{}-trained policies transfer zero-shot to a full MPM sand bed on flat, sloped, and unseen uneven terrains without falling, matching MPM-trained policies at 2 versus 120 GPU-hours per policy.
In three hardware trials, a \ours{}-trained policy also walks on real sand.
Our results suggest that the cost of particle simulation can be paid once, when the contact model is trained, after which policies can be trained on sand at the parallel scale of rigid-body RL.

\section{Related Work}
\label{sec:related}

Analytical and semi-empirical models avoid simulating particles. The Soil Contact
Model (SCM)~\citep{buse2016scm,krenn2011scm} stores the terrain as an elevation map that deforms under load,
while resistive force theory (RFT)~\citep{agarwal2023rft3d,brown2026rftsim,li2013terradynamics,treers2021rft3d}
sums empirical stresses over the elements of a body's surface, each depending on depth,
orientation, and direction of motion. We take the elevation map from SCM and the element-wise sum
from RFT, but learn the stresses from MPM and treat them as limits on the contact force, not as
the force itself. A maximum-dissipation solver, as in rigid-body frictional contact and
ContactNets~\citep{drumwright2010dissipation,goyal1991limit,pfrommer2020contactnets}, then picks
the wrench within these limits, so a foot can rest on sand without mobilizing its full strength.

Deformable and granular terrain models have enabled legged locomotion for
quadrupeds~\citep{choi2023quadruped}, bipeds~\citep{chen2026biped,luo2025mild}, and
humanoids via fixed-plane RFT (GM-Loco~\citep{kamohara2026gmloco}). Complementary to analytical simulation approaches, an alternative paradigm learns a fast neural surrogate of an expensive physics simulator for policy
training and validates policies in the reference simulator, as in
NeRD~\citep{ataei2026flashnerd,xu2025nerd}, which learns a robot's rigid-body dynamics. \ours{} brings this surrogate-simulation
approach to granular media while restricting learning strictly to sand contact,
keeping the robot's rigid-body dynamics intact.

\section{Neural Sand Contact}
\label{sec:method}

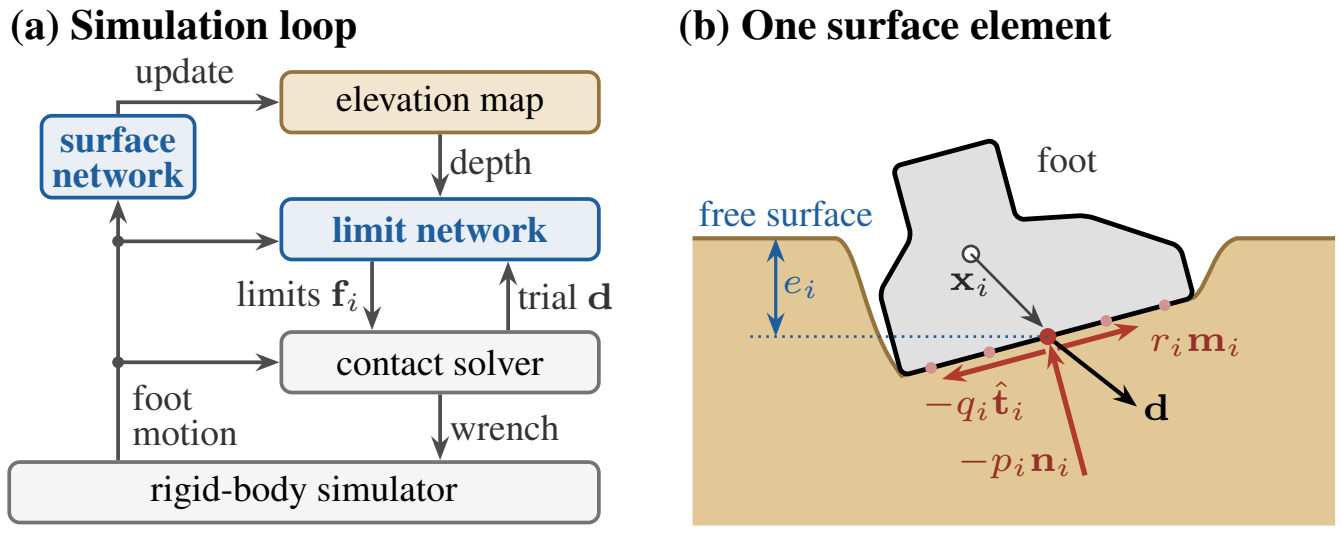
\begin{figure}[t]
\centering
\definecolor{cstate}{RGB}{31,94,156}
\definecolor{cforce}{RGB}{176,58,46}
\begin{tikzpicture}[font=\scriptsize, >={Stealth[length=4.5pt]},
  box/.style={draw=black!55, line width=0.7pt, rounded corners=2pt, fill=black!4, align=center,
    inner sep=2.5pt, minimum height=0.4cm},
  learned/.style={box, draw=cours, fill=cours!10, text=cours, font=\scriptsize\bfseries},
  state/.style={box, draw=sandline, fill=sand!45},
  flow/.style={->, line width=0.7pt, draw=black!70},
  lab/.style={font=\scriptsize, text=black!80, inner sep=1.5pt, align=left}]

\begin{scope}[shift={(0,0)}]
  \node[anchor=north west, font=\footnotesize\bfseries, inner sep=0pt] at (-0.1,3.42) {(a) Simulation loop};
  \node[state,   minimum width=2.1cm] (em) at (2.75,2.80) {elevation map};
  \node[learned, minimum width=2.1cm] (ln) at (2.75,1.96) {limit network};
  \node[box,     minimum width=2.1cm] (cs) at (2.75,1.08) {contact solver};
  \node[box,     minimum width=3.9cm] (rb) at (1.85,0.22) {rigid-body simulator};
  \node[learned, align=center, inner sep=2pt] (sn) at (0.62,2.44) {surface\\[-1.5pt]network};
  \draw[flow] (em.south) -- (ln.north) node[midway, right, lab] {depth};
  \draw[flow] ([xshift=-0.45cm]ln.south) -- ([xshift=-0.45cm]cs.north) node[midway, left, lab] {limits $\mathbf f_i$};
  \draw[flow] ([xshift=0.45cm]cs.north) -- ([xshift=0.45cm]ln.south) node[midway, right, lab] {trial $\mathbf d$};
  \draw[flow] (cs.south) -- (cs.south |- rb.north) node[midway, right, lab] {wrench};
  \draw[flow] (sn.south |- rb.north) -- (sn.south);
  \coordinate (lnin) at ([yshift=-0.08cm]ln.west);
  \fill[black!70] (sn.south |- lnin) circle (1.1pt);
  \draw[flow] (sn.south |- lnin) -- (lnin);
  \fill[black!70] (sn.south |- cs.west) circle (1.1pt);
  \draw[flow] (sn.south |- cs.west) -- (cs.west);
  \node[lab, anchor=west, align=left] at ([xshift=1pt,yshift=0.3cm]sn.south |- rb.north) {foot\\[-1.5pt]motion};
  \draw[flow] (sn.north) |- (em.west);
  \node[lab, anchor=south west, inner sep=1pt] at ([xshift=2pt,yshift=1pt]sn.north |- em.west) {update};
\end{scope}

\begin{scope}[shift={(4.42,0)}]
  \node[anchor=north west, font=\footnotesize\bfseries, inner sep=0pt] at (-0.1,3.42) {(b) One surface element};
  \coordinate (el) at (2.35,1.25);
  \fill[sand] (0,0) -- (0,1.9) -- (0.95,1.9) .. controls (1.1,1.86) and (1.13,1.3) .. (1.384,0.991)
      -- (3.316,1.509) .. controls (3.42,1.6) and (3.45,1.86) .. (3.6,1.9) -- (4.25,1.9) -- (4.25,0) -- cycle;
  \draw[sandline, line width=0.8pt] (0,1.9) -- (0.95,1.9) .. controls (1.1,1.86) and (1.13,1.3) .. (1.384,0.991)
      -- (3.316,1.509) .. controls (3.42,1.6) and (3.45,1.86) .. (3.6,1.9) -- (4.25,1.9);
  \node[lab, text=cstate, anchor=south west, inner sep=1pt] at (0.0,1.94) {free surface};
  \begin{scope}[shift={(el)}, rotate=15]
    \draw[line width=0.9pt, fill=black!12, rounded corners=1.5pt]
      (-1,0) -- (1,0) -- (1,0.35) -- (0.45,0.71) -- (0,0.8) -- (0,1.35) -- (-0.7,1.35) -- (-0.7,0.87) -- (-1,0.57) -- cycle;
    \foreach \x in {-0.8,-0.4,0.4,0.8} \fill[cforce!55] (\x,0) circle (1.1pt);
    \coordinate (ref) at (-0.35,0.66);
    \draw[->, cforce, line width=1.0pt] (0,-0.95) -- (0,-0.05);
    \draw[->, cforce, line width=1.0pt] (-0.04,-0.09) -- (-0.75,-0.09);
    \draw[->, cforce, line width=1.0pt] (0.04,-0.09) -- (0.6,-0.09);
    \coordinate (ptail) at (0,-0.95); \coordinate (qmid) at (-0.42,-0.09); \coordinate (rtip) at (0.6,-0.09);
    \draw[->, black, line width=0.8pt] (0,0) -- (0.45,-0.6) coordinate (dtip);
  \end{scope}
  \node[lab, anchor=west] at (2.22,2.42) {foot};
  \draw[black!75, line width=0.5pt, fill=white] (ref) circle (1.5pt);
  \draw[->, black!75, line width=0.5pt] (ref) -- ($(el)+(-0.03,0.06)$) node[pos=0.42, left, lab, text=black!85, inner sep=1.5pt] {$\mathbf x_i$};
  \fill[cforce] (el) circle (1.6pt);
  \node[lab, text=cforce!85!black, anchor=east, inner sep=1.5pt] at ($(ptail)+(-0.02,0.08)$) {$-p_i\mathbf n_i$};
  \node[lab, text=cforce!85!black, anchor=north, inner sep=2pt] at ($(qmid)+(-0.1,-0.02)$) {$-q_i\hat{\mathbf t}_i$};
  \node[lab, text=cforce!85!black, anchor=north west, inner sep=1pt] at ($(rtip)+(0.03,-0.01)$) {$r_i\mathbf m_i$};
  \node[lab, text=black, anchor=west, inner sep=1pt] at (dtip) {$\mathbf d$};
  \draw[cstate, densely dotted, line width=0.5pt] (el) -- (0.38,1.25);
  \draw[<->, cstate, line width=0.6pt] (0.55,1.9) -- (0.55,1.25) node[midway, right, lab, text=cstate, inner sep=1pt] {$e_i$};
\end{scope}
\end{tikzpicture}%
\caption{
\ours{} in the simulation loop.
(a) The limit network takes each element's depth from the elevation map and its motion
from the simulator and predicts its force limit $\mathbf f_i$. The contact solver
proposes trial motions $\mathbf d$, gets the limits back, and returns the contact wrench. The
surface network updates the map.
(b) One surface element at position $\mathbf x_i$ and depth $e_i$. Pressure $-p_i\nn_i$ acts
normal to the surface, traction $-q_i\hat{\mathbf t}_i$ resists sliding under the trial motion
$\mathbf d$, and traction $r_i\mathbf m_i$ acts along the slope
(Equation~\eqref{eq:element}).
}
\label{fig:method}
\end{figure}

We simulate a humanoid on sand by coupling a standard rigid-body simulator for the robot with
a learned contact model for the sand. MuJoCo Warp, via Newton~\citep{newton2025}, advances
the robot exactly as in our MPM baseline, while \ours{} supplies the
contact wrench on each foot (Figure~\ref{fig:method}).

\ours{} has three parts, a \emph{surface network} that updates an
elevation map as bodies deform the sand, a \emph{limit network} that predicts per-element
directional force limits, and a \emph{contact solver} that resolves the contact wrench
within those limits.

\subsection{Surface network}
\label{sec:surface}

We represent the sand as an elevation map, which covers flat, sloped, and uneven terrain
and gives the penetration depth below the local free surface that governs granular
resistance~\citep{askari2016intrusion,kang2018archimedes}. Each cell $j$ stores the surface
height $h_j$ and a mass-equivalent height $\bar h_j$ (the column height at rest density).

A convolutional network (CNN) updates both heights every 25\,ms. Per cell, it reads
terrain features (spatial gradients of $h_j$ and $\bar h_j$, their difference, and their change since the
last update) together with overhead body features including coverage fraction, sand
height relative to the body's lowest point, body thickness, and the body's surface velocity
there. It predicts a flux $J_{jl}=-J_{lj}$ of sand between adjacent cells $j$ and $l$ and, near
intruding bodies, a surface-height increment $\Delta h_j$, so that
$\bar h_j \leftarrow \bar h_j - \sum_{l} J_{jl}$ and $h_j \leftarrow h_j + \Delta h_j$.
Sand moves between cells only through these fluxes, so mass
is conserved by construction. Footprints persist in this map, and because the limit
network reads depths from it, the force on a foot returning to an earlier footprint reflects
the lowered surface.

\subsection{Limit network}
\label{sec:limit}

Following resistive force theory (RFT), we discretize each intruding body's surface into
elements, where element $i$ has area $a_i$, outward unit normal $\nn_i$, and position
$\mathbf x_i$ relative to a reference point fixed on the body, about which contact torques
are taken (Figure~\ref{fig:method}b). A shared multilayer perceptron (MLP)
$F_\theta$ predicts the element's directional force limit from its geometry, current
motion, contact area, and motion history. Motion history is encoded by multi-timescale
low-pass filters of normalized body speed and by the length of the body's unit
direction of motion averaged over its last few millimeters of travel. This length is zero
before any motion and one in steady motion, and it keeps its value when the body stops, so
the network can tell a foot that has just come to rest on displaced sand from one that has
not moved.

\textit{Element force limit.} Because sand resistance depends on the direction of intrusion,
we condition the limit on a \emph{trial twist} $\mathbf d=(\mathbf d_v,\mathbf d_\omega)$,
given by the prescribed trajectory or proposed by the contact solver
(Section~\ref{sec:solve}) and normalized so that $\|\mathbf d_v\|+\ell\,\|\mathbf d_\omega\|\leq 1$ for a fixed
length $\ell=0.1$\,m. For a given $\mathbf d$, $F_\theta$ predicts nonnegative normal
pressure $p_i$, nonnegative traction $q_i$ against sliding, signed traction
$r_i$ along the element's up-slope direction, and a nonnegative dimensionless inertial factor $\kappa_i$.
Combining static and inertial resistance gives the element force limit
(Figure~\ref{fig:method}b):
\begin{equation}
    \begin{aligned}
        \mathbf f_i = a_i\,c_i\,\Big[\,&\underbrace{\rho(e_i)\big(-p_i\nn_i - q_i\hat{\mathbf t}_i + r_i\mathbf m_i\big)}_{\text{static resistance}}\\
         &\underbrace{-\,g(e_i)\,\kappa_i\,\varrho\,u_{n,i}^2\,\nn_i}_{\text{inertial resistance}}\,\Big] .
    \end{aligned}
\label{eq:element}
\end{equation}
In the static term, pressure $p_i$ acts along the inward normal $-\nn_i$, and traction $q_i$
opposes tangential trial velocity along unit vector $\hat{\mathbf t}_i$ (the tangential
direction of $\mathbf d_v+\mathbf d_\omega\times\mathbf x_i$). The direction of the signed
traction $r_i$ does not depend on the motion. It acts along $\mathbf m_i$ (the projection of $\hat{\mathbf z}$ onto the
element plane, which points up its slope), letting sand push an inclined element up or down its own surface regardless
of motion direction. The inertial term captures resistance from accelerating sand of density
$\varrho$, as in dynamic RFT~\citep{agarwal2021drft}. It scales with the squared inward
speed $u_{n,i}=\max(0,\nn_i\cdot\dot{\mathbf x}_i)$, where
$\dot{\mathbf x}_i=\mathbf v_b+\boldsymbol\omega_b\times\mathbf x_i$ comes from the body's
twist $(\mathbf v_b,\boldsymbol\omega_b)$ (taken after the unconstrained rigid-body step for
free bodies, Section~\ref{sec:solve}).

\textit{Depth and contact modulation.} Four geometric factors tie Equation~\eqref{eq:element}
to the deforming elevation map.
\begin{itemize}
\item \emph{Penetration depth $e_i$.} Blends depth below the adjacent free surface $D_i$
(downward and sideways elements) with depth below directly overlying sand $b_i$
(upward-facing elements) via $e_i=(1-\nu_i)D_i+\nu_i b_i$, with
$\nu_i=[\nn_i\cdot\hat{\mathbf z}]_0^1$, clipping $[\cdot]_0^1$, and a $0.5$\,m cap.
\item \emph{Static ramp $\rho(e_i)$.} Smoothly vanishes above the surface and scales
linearly with depth below it as in RFT, given by
$\rho(e)=\tfrac{s}{e_0}\ln(1+\exp((e-\delta)/s))$ with $s=3$\,mm, $e_0=5$\,cm, and a
learned contact offset $\delta$ ($0.2$--$0.9$\,mm across model seeds).
\item \emph{Inertial gate $g(e_i)$.} Turns on inertial drag smoothly across the sand
interface via $g(e)=[(e+1\,\mathrm{cm})/(2\,\mathrm{cm})]_0^1$.
\item \emph{Gap check $c_i$.} Prevents elements suspended over an old footprint from reading
spurious depth from beside the body, using
$c_i=\nu_i+(1-\nu_i)[(b_i+2\,\mathrm{cm})/(1.5\,\mathrm{cm})]_0^1$ to shut off downward and
sideways elements once the local surface drops $0.5$--$2$\,cm below them.
\end{itemize}

\textit{Relation to RFT and wrench limit.} While the element sum, linear depth scaling, and
inertial drag mirror dynamic RFT~\citep{agarwal2021drft,li2013terradynamics}, RFT fixes
stresses relative to an undisturbed plane whereas \ours{} learns them as limits on a
deforming surface, read through our geometric factors $e_i$, $g$, and $c_i$. Summing element forces and
moments about the reference point yields the directional wrench limit
$\Lim(\mathbf d)=\sum_i(\mathbf f_i,\mathbf x_i\times\mathbf f_i)$.

\subsection{Contact wrench solver}
\label{sec:solve}

The directional limit specifies how much the sand \emph{can} resist. The contact wrench is
how much it \emph{does} resist. For prescribed motion the two coincide because the sand
yields along the trajectory, whereas a free body only mobilizes as much resistance as needed
to oppose its motion. By the maximum-dissipation
principle~\citep{drumwright2010dissipation}, we select the admissible wrench that minimizes
the body's post-contact kinetic energy:
\begin{equation}
\begin{aligned}
\ww &= \arg\min_{\ww' \in \mathcal W}
  \underbrace{\tfrac12\,\vv'^{\top}\mathbf W^{-1}\vv'}_{\text{kinetic energy after contact}} ,\\
\vv' &= \underbrace{\vv^{*}}_{\text{twist without sand}}
  + \underbrace{\dt\,\mathbf W\,\ww'}_{\text{change due to sand}} ,\\
\mathcal W &= \Big\{
  \underbrace{\textstyle\sum_k \lambda_k\,\Lim(\mathbf d_k)}_{\text{blend of directional limits}}
  \ :\ \lambda_k \ge 0,\ \textstyle\sum_k \lambda_k \le 1\Big\} .
\end{aligned}
\label{eq:solve}
\end{equation}
Here $\vv^*$ is the body's twist after the rigid-body step without sand, $\vv'$ is its twist
after applying candidate wrench $\ww'$ over $\dt=5$\,ms, and $\mathbf W$ is the
six-dimensional inverse inertia about the center of mass. The admissible set $\mathcal W$
takes convex combinations of directional limits and zero ($\sum_k\lambda_k\le 1$), allowing
the sand to stop the body where it is strong enough and yield at its limit where it is not.
All elements share the body-level weights $\lambda_k$, scaling together while differing
through their local limits.

We solve Equation~\eqref{eq:solve} with six Frank--Wolfe updates starting from $\ww=0$ (so
the first query follows $\vv^*$). Each iteration normalizes the residual twist $\vv'$ to a
trial twist $\mathbf d_k$, evaluates $\Lim(\mathbf d_k)$, and advances the wrench along a
line search.

Each foot of the humanoid is one intruding body. Following MPM's coupling scheme,
$\mathbf W$ is the effective inverse inertia of the foot with the robot attached in its
reference pose, rather than that of an isolated foot. The wrench is applied at the
foot link's center of mass in the rigid-body solver.

\section{Training on Scripted Contacts}
\label{sec:data}

\begin{figure}[t]
\centering
\begin{tikzpicture}[x=0.9cm, y=0.9cm, font=\scriptsize, >={Stealth[length=3.5pt]},
  mot/.style={->, coursdark, line width=0.8pt},
  load/.style={->, phred!85!black, line width=1.1pt},
  ttl/.style={font=\scriptsize, text=black!85, anchor=north, inner sep=1pt},
  hdr/.style={font=\scriptsize\bfseries, text=black!85, anchor=west, inner sep=0pt},
  body/.style={line width=0.6pt, fill=black!18}]
\def\X{1.3}%
\def\G{0.35}%
\def\YB{3.0}%
\def\YM{1.25}%
\newcommand{\foot}[4][1]{\begin{scope}[shift={(#2,#3)}, rotate=#4, scale=#1]
  \draw[body, rounded corners=0.6pt] (-0.42,0) rectangle (0.42,0.13);
  \draw[body] (-0.2,0.13) -- (-0.14,0.42) -- (0.02,0.42) -- (0.06,0.13);
\end{scope}}
\newcommand{\band}[1]{\fill[sand] (0,0) rectangle (#1,\G); \draw[sandline, line width=0.7pt] (0,\G) -- (#1,\G);}

\node[hdr] at (0,{\YB+0.62}) {Body};
\node[hdr] at (0,{\YM+0.62}) {Motion};
\node[hdr] at (0,0.34) {Terrain};
\draw[black!30, line width=0.4pt] (0,2.6) -- (9.55,2.6) (0,0.85) -- (9.55,0.85);

\begin{scope}[shift={({\X+0.275},\YB)}]
  \band{2.2}
  \foot{1.1}{\G-0.02}{0}
  \node[ttl] at (1.1,-0.05) {single foot};
\end{scope}
\begin{scope}[shift={({\X+3.025},\YB)}]
  \band{2.2}
  \draw[body] (0.28,\G) rectangle ++(0.36,0.36);
  \draw[body] (1.1,{\G+0.17}) circle (0.19);
  \draw[body] (1.58,\G) rectangle (1.94,{\G+0.38});
  \draw[body] (1.76,{\G+0.38}) ellipse (0.18 and 0.055);
  \node[ttl] at (1.1,-0.05) {box, sphere, cylinder};
\end{scope}
\begin{scope}[shift={({\X+5.775},\YB)}]
  \band{2.2}
  \begin{scope}[shift={(1.15,\G)}, scale=0.8, line width=0.7pt, line cap=round, draw=cmpm]
    \draw (-0.12,0.02) -- (-0.2,0.3) -- (0.0,0.56);
    \draw (0.3,0.14) -- (0.12,0.34) -- (0.0,0.56);
    \draw (0.0,0.56) -- (0.02,0.92);
    \fill[cmpm] (0.03,1.02) circle (0.075);
    \draw[line width=1.1pt] (-0.24,0.02) -- (-0.04,0.02) (0.2,0.1) -- (0.4,0.18);
  \end{scope}
  \draw[black!55, line width=0.5pt, decorate, decoration={zigzag, segment length=2.5pt, amplitude=1.3pt}] (1.15,{\G+0.45}) -- (0.55,{\G+0.45});
  \draw[black!55, line width=1pt] (0.55,{\G+0.3}) -- (0.55,{\G+0.6});
  \node[ttl] at (1.1,-0.05) {whole robot, held};
\end{scope}

\begin{scope}[shift={({\X},\YM)}]
  \band{1.25}
  \foot[0.8]{0.72}{\G+0.2}{-16}
  \draw[mot] (0.2,{\G+0.82}) -- ++(0.25,-0.38);
  \node[ttl] at (0.625,-0.05) {landing};
\end{scope}
\begin{scope}[shift={({\X+1.375},\YM)}]
  \band{1.25}
  \foot[0.8]{0.62}{\G-0.04}{0}
  \draw[load] (0.6,{\G+0.9}) -- ++(0,-0.46);
  \node[ttl] at (0.625,-0.05) {stance};
\end{scope}
\begin{scope}[shift={({\X+2.75},\YM)}]%
  \fill[sand] (0,0) rectangle (1.25,1.2);
  \draw[body, rounded corners=1.5pt] (0.42,0.44) rectangle (0.83,0.76);
  \foreach \a in {0,90,180,270} \draw[mot] ($(0.625,0.6)+(\a:0.3)$) -- ++(\a:0.25);
  \draw[mot] (0.98,1.02) arc (45:120:0.26);
  \node[ttl] at (0.625,-0.05) {step, pivot};
\end{scope}
\begin{scope}[shift={({\X+4.125},\YM)}]
  \band{1.25}
  \foot[0.8]{0.6}{\G+0.12}{-32}
  \draw[load] (0.44,{\G+0.88}) -- ++(0.06,-0.34);
  \draw[mot] (1.02,{\G+0.5}) arc (60:-20:0.3);
  \node[ttl] at (0.625,-0.05) {toe sweep};
\end{scope}
\begin{scope}[shift={({\X+5.5},\YM)}]
  \fill[sand] (0,0) rectangle (1.25,{\G+0.12}); \draw[sandline, line width=0.7pt] (0,{\G+0.12}) -- (1.25,{\G+0.12});
  \foot[0.8]{0.62}{\G-0.2}{0}
  \draw[mot] (0.6,{\G+0.32}) -- ++(0,0.5);
  \node[ttl] at (0.625,-0.05) {pull-out};
\end{scope}
\begin{scope}[shift={({\X+6.875},\YM)}]
  \band{1.25}
  \draw[body] (0.1,\G) rectangle ++(0.3,0.3);
  \draw[mot] (0.45,{\G+0.15}) -- ++(0.3,0);
  \draw[body] (0.98,{\G+0.72}) circle (0.14);
  \draw[load] (0.98,{\G+0.54}) -- ++(0,-0.4);
  \node[ttl] at (0.625,-0.05) {push, release};
\end{scope}

\begin{scope}[shift={({\X},0)}]
  \fill[sand] (0,0) rectangle (1.5,0.45); \draw[sandline, line width=0.7pt] (0,0.45) -- (1.5,0.45);
  \node[ttl] at (0.75,-0.05) {flat};
\end{scope}
\begin{scope}[shift={({\X+1.7},0)}]
  \fill[sand] (0,0) -- (0,0.2) -- (1.5,0.62) -- (1.5,0) -- cycle;
  \draw[sandline, line width=0.7pt] (0,0.2) -- (1.5,0.62);
  \node[ttl] at (0.75,-0.05) {ramp};
\end{scope}
\begin{scope}[shift={({\X+3.4},0)}]
  \fill[sand] (0,0) -- (0,0.45) -- plot[domain=0:1.5, samples=40] (\x,{0.45+0.1*sin(\x*360/0.75)}) -- (1.5,0) -- cycle;
  \draw[sandline, line width=0.7pt] plot[domain=0:1.5, samples=40] (\x,{0.45+0.1*sin(\x*360/0.75)});
  \node[ttl] at (0.75,-0.05) {uneven sand};
\end{scope}
\draw[mot] ({\X+5.35},0.42) -- ++(0.4,0);
\node[anchor=west, inner sep=2pt] at ({\X+5.77},0.42) {prescribed motion};
\draw[load] ({\X+5.35},0.02) -- ++(0.4,0);
\node[anchor=west, inner sep=2pt] at ({\X+5.77},0.02) {load on a free body};
\end{tikzpicture}%
\caption{Each scripted contact combines a body, a motion and a terrain.}
\label{fig:data}
\end{figure}
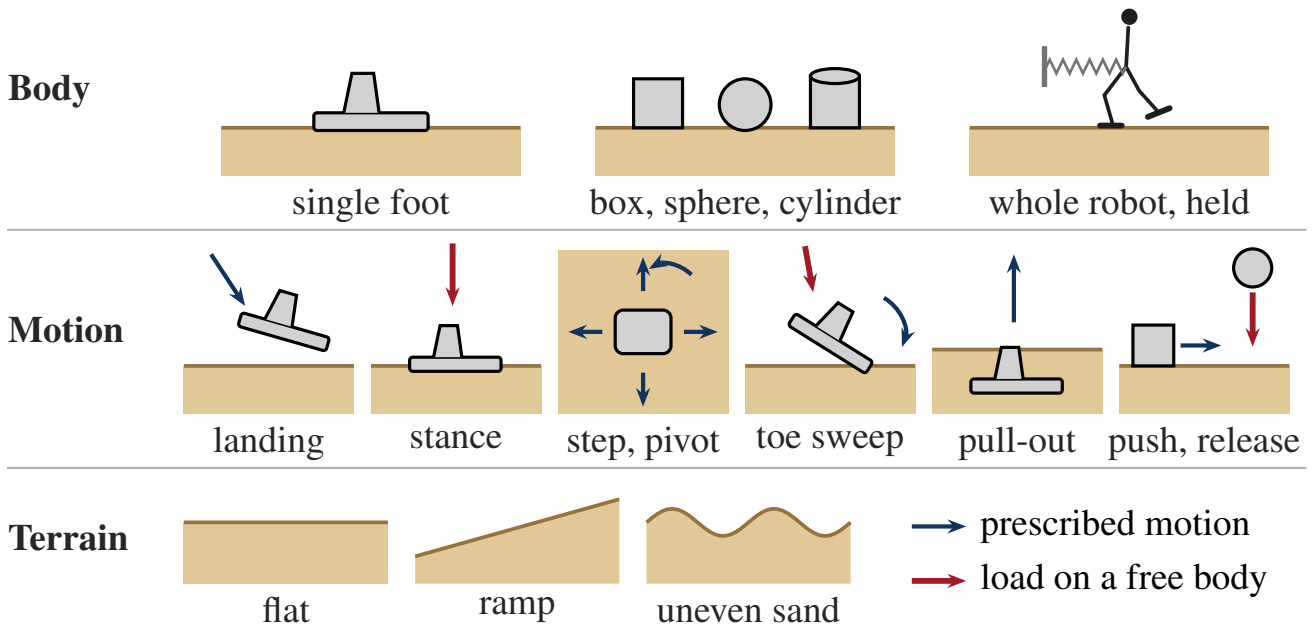

We train the limit network on scripted contacts only. Recording walks would first require
a policy that already walks on sand in MPM, the cost we set out to avoid, and would fit the
model to that policy's gait. Nine script families cover the contact regimes of a walking step, from
landing and stance loading to pivoting and pull-out, varying body geometry, load, motion
primitive, and terrain profile (Figure~\ref{fig:data}). We generate all recordings at
200\,Hz using Newton's implicit MPM~\citep{newton2025}, with sand density
$1{,}600$\,kg/m$^3$, friction coefficient $0.48$~\citep{daviet2026mixed}, particle spacing
$3.2$\,cm, and grid spacing $4$\,cm.

Supervision matches the physics of each script type. For prescribed motions, where the sand
yields along the trajectory, the recorded MPM wrench directly supervises $\Lim(\mathbf d)$.
For released or loaded free bodies, the recorded wrench supervises the contact wrench
returned by Equation~\eqref{eq:solve}. Both minimize
one-step-ahead squared wrench error  (normalizing forces by $100$\,N and torques by
$10$\,N\,m), and we retain the checkpoint with lowest relative validation force error.

The surface network is trained separately on the same recordings by unrolling its height
updates along the recorded body trajectories from MPM's initial surface, minimizing a
smooth-L1 loss on both height channels at every step.

\section{Experimental Design}
\label{sec:setup}

\subsection{Contact-force test}
We benchmark \ours{} against planar RFT~\citep{kamohara2026gmloco}, fitting RFT to the 12
prescribed single-body training sets where its explicit force law applies. \ours{} trains on
all 42 sets, which also include released bodies and held-robot contacts where a suspended
humanoid executes scripted leg motions. Predictions are scored by normalized force RMSE,
defined as the RMS vector error divided by the RMS MPM force magnitude.

\subsection{Policy training in \ours{} and MPM}
\label{sec:training}

We train blind (no terrain observation) Unitree G1 velocity-tracking policies (29 joints at
50\,Hz, physics at 200\,Hz) using parallel PPO~\citep{rudin2022walk,schulman2017ppo} and the
Isaac Lab G1 reward~\citep{mittal2025isaaclab} adapted to detect foot contact from vertical
sand force. Policies train on level sand and $5^\circ$/$10^\circ$ slopes. Every 10\,s,
commands are sampled from $[-0.5, 1.0]$\,m/s forward, $\pm 0.5$\,m/s laterally, and
$\pm 0.5$\,rad/s in yaw, with 20\,\% standing.

We compare \ours{} and moving-patch MPM as practical training tools, tuning each to its
hardware budget under one shared transfer test. \ours{} simulates 8,192 parallel robots on
one GB300 GPU, whereas moving-patch MPM simulates 1,024 robots across four GB300s (22,500
particles per robot), giving \ours{} $32\times$ more environments per GPU. Slopes
are encoded in the elevation map for \ours{} and by shearing the sand layer in MPM. To ease
exploration before policies learn to balance on yielding sand, both trainers anneal a
sand-strength multiplier from $6$ to $1$ (scaling force limits over 750 updates in \ours{}
and sand density over 1,500 updates in MPM).

\subsection{Policy transfer test}
\label{sec:test}
\label{sec:naming}

We select one training recipe and checkpoint per simulator in a single MPM validation pass,
then freeze all models and policies before the transfer test. All policies are tested
in the same full MPM tray ($9.6 \times 4.8$\,m, $0.3$\,m depth, $>400{,}000$
particles) over 6\,s episodes, omitting commands whose paths leave the tray. Slopes
tilt the whole tray and uneven beds are sculpted on level sand (terrains as in
Figure~\ref{fig:data}).

We evaluate two pass/fail walking benchmarks, \emph{walks forward} (level sand and
$\pm 10^\circ$ slopes) and \emph{walks forward on uneven sand} (short waves, mounds, and
hollows). Passing requires a policy to stay upright, avoid deep sinking, and track
commanded forward speed across every terrain in the benchmark. On eligible forward episodes,
each terrain's mean ratio of achieved to commanded horizontal speed must lie in
$[0.8, 1.2]$. Across all velocity commands, wading (any measured body part above the lower
shins dropping below the settled surface) may occur in at most $1\,\%$ of steps, and at
most one fall is permitted when $\ge 36$ flat/slope or $\ge 24$ uneven episodes are
evaluated (zero otherwise), where a fall is pelvis tilt $>45^\circ$ or height $<0.342$\,m
above the nominal surface or $<0.2$\,m above the lower ankle.

\section{Results}
\label{sec:results}

\begin{figure*}[t]
\centering
\begin{tikzpicture}
\node[anchor=south west, inner sep=0] (im) at (0,0)
  {\includegraphics[width=\textwidth]{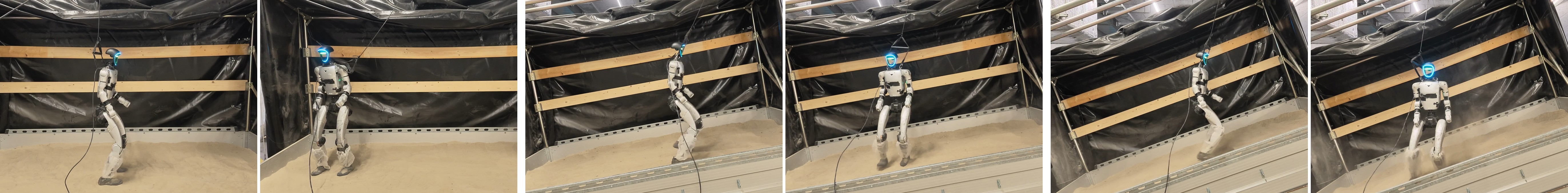}};
\begin{scope}[x={(im.south east)}, y={(im.north west)}]
\foreach \x/\t in {0.0000/level, 0.3350/$10^\circ$, 0.6701/$20^\circ$}
  \node[anchor=north west, inner sep=2pt, fill=black, fill opacity=0.6, text opacity=1, text=white,
    font=\scriptsize\bfseries\boldmath] at (\x, 1) {\t};
\end{scope}
\end{tikzpicture}
\caption{Initial hardware trials: a Unitree G1 walking on a sand bed that is level, tilted
by $10^\circ$ and by $20^\circ$. Training covered slopes up to $10^\circ$, and the $20^\circ$ slope is out of distribution.} 
\label{fig:real}
\end{figure*}

\subsection{Contact-force prediction}
\label{sec:force}

\ours{} reproduces MPM contact forces far more accurately than fitted RFT across every
terrain and body category (Table~\ref{tab:force}). Across the full test suite, \ours{}
lowers normalized force RMSE from $68.6\,\%$ to $26.0\,\%$. On the like-for-like prescribed single-body split (computed after the test), where both models
follow identical trajectories, \ours{} \textbf{nearly halves the error} ($32.1\,\%$ versus
$60.7\,\%$).

For scale, MPM itself does not repeat exactly. Two validation runs of the same foot motions
with different initial particle placements differ from each other by $25.4\,\%$ RMSE.
\begin{table}[t]
\centering\footnotesize
\caption{Normalized force RMSE on the test recordings as a percentage of MPM's RMS force on the same steps.
}
\label{tab:force}
\setlength{\tabcolsep}{4pt}
\begin{tabular}{@{}lrcc@{}}
\toprule
 & recordings & \ours{} & RFT \\
\midrule
all groups & 10,578 & 25.99 & 68.57 \\
flat & 3,666 & 27.53 & 64.38 \\
slopes & 3,062 & 18.77 & 62.31 \\
uneven & 2,408 & 20.61 & 64.47 \\
held robot & 1,442 & 36.41 & 85.63 \\
\bottomrule
\end{tabular}
\end{table}

\subsection{Walking in full MPM}
\label{sec:walk}

\begin{table}[t]
\centering\footnotesize
\caption{Walking in the full MPM tray in the transfer test (80 episodes per
policy, including standing commands). Speed ratios are means over three policy runs, with
runs' range in brackets.}
\label{tab:walk}
\setlength{\tabcolsep}{5pt}
\begin{tabular}{@{}lcc@{}}
\toprule
 & \ours{} & MPM \\
\midrule
\multicolumn{3}{@{}l}{\emph{Speed ratio}}\\
flat & 0.94 [0.91, 0.96] & 0.90 [0.86, 0.95] \\
up 10$^\circ$ & 0.89 [0.89, 0.90] & 0.90 [0.89, 0.92] \\
down 10$^\circ$ & 0.96 [0.95, 0.97] & 0.85 [0.790, 0.92] \\
short waves & 0.93 [0.89, 0.95] & 0.89 [0.84, 0.95] \\
mounds, hollows & 0.94 [0.90, 0.97] & 0.90 [0.87, 0.95] \\
\midrule
\multicolumn{3}{@{}l}{\emph{Policies passing each test}}\\
walks forward & 3 of 3 & 2 of 3 \\
walks forward on uneven sand & 3 of 3 & 3 of 3 \\
\midrule
\multicolumn{3}{@{}l}{\emph{Training of each policy}}\\
parallel environments & 8,192 & 1,024 \\
control steps (millions) & 330 & 100 \\
GPU-hours & 2.0 & 120.0 \\
\bottomrule
\end{tabular}
\end{table}

Policies trained on planar sand in \ours{} transfer zero-shot to full MPM \textbf{without a single
fall} across any seed or terrain, matching moving-patch MPM policies at \textbf{\boldmath$60\times$ lower
training compute} (2.0 versus 120.0 GPU-hours per policy, Table~\ref{tab:walk}). All three
\ours{} seeds pass both benchmarks, generalizing cleanly to unseen uneven sand (speed ratios
of $0.93$--$0.94$) and maintaining stronger downhill tracking ($0.96$ versus $0.85$). Among
the three MPM seeds, all three pass \emph{walks forward on uneven sand} and two pass
\emph{walks forward}. The remaining seed tracks downhill at $0.790$ against the $0.80$
bound, within the $0.030$ variation between two runs of the test.

\subsection{Training cost and throughput}
\label{sec:compare}

\begin{figure}[t]
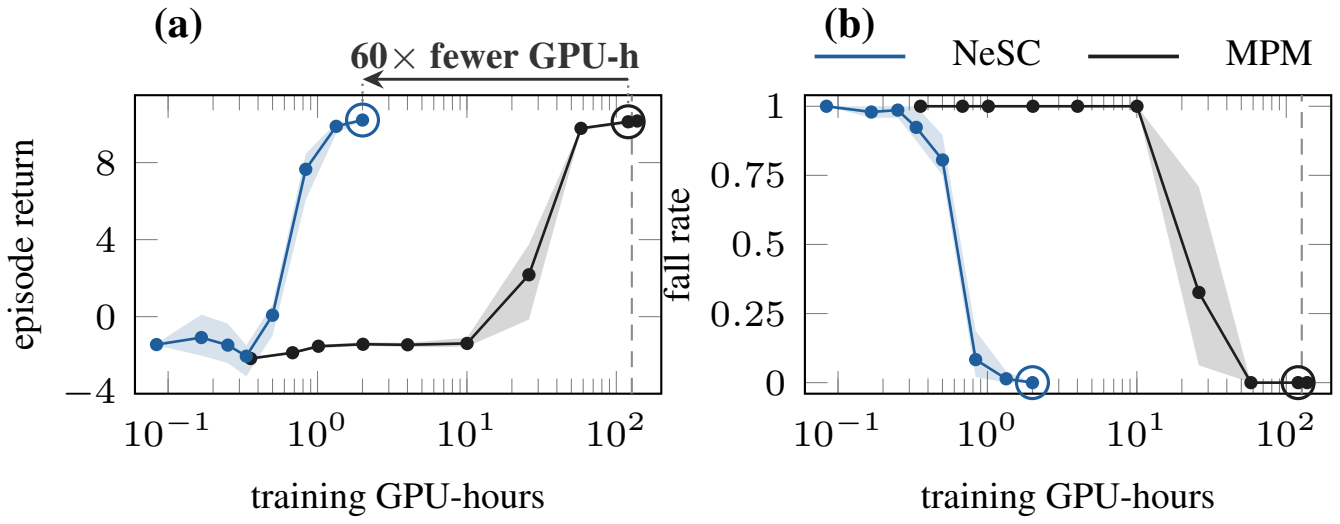

    \centering
    \begin{tikzpicture}
\begin{axis}[name=a, width=0.57\columnwidth, height=1.4in, xmode=log, xmin=0.06, xmax=200,
  tick style={black!50}, tick label style={font=\scriptsize}, label style={font=\scriptsize},
  xtick={0.1,1,10,100}, ylabel shift=-3pt,
  xlabel={training GPU-hours}, title style={font=\footnotesize\bfseries, at={(0,1)}, anchor=south west},
  ymin=-4, ymax=11.5, ytick={-4,0,4,8}, ylabel={episode return}, title={(a)}]
  \draw[black!45, densely dashed] (axis cs:127,-4) -- (axis cs:127,11.5);
  \input{figures/fig_curves_a}
  \coordinate (nesc-ring) at (axis cs:2.001,10.21);
  \coordinate (mpm-ring) at (axis cs:120,10.12);
  \coordinate (nesc-cost) at (axis cs:2.001,11.5);
  \coordinate (mpm-cost) at (axis cs:120,11.5);
\end{axis}
\begin{axis}[name=b, at={(a.east)}, anchor=west, xshift=0.95cm, width=0.57\columnwidth, height=1.4in, xmode=log, xmin=0.06, xmax=200,
  tick style={black!50}, tick label style={font=\scriptsize}, label style={font=\scriptsize},
  xtick={0.1,1,10,100}, ylabel shift=-3pt,
  xlabel={training GPU-hours}, title style={font=\footnotesize\bfseries, at={(0,1)}, anchor=south west},
  legend style={at={(0.5,1.035)}, anchor=south, draw=none, fill=none,
    inner sep=0pt, font=\scriptsize, legend columns=2, column sep=0.65em},
  ymin=-0.04, ymax=1.04, ytick={0,0.25,0.5,0.75,1}, ylabel={fall rate}, title={(b)}]
  \addlegendimage{cours, line width=0.7pt}
  \addlegendentry{\ours{}}
  \addlegendimage{cmpm, line width=0.7pt}
  \addlegendentry{MPM}
  \draw[black!45, densely dashed] (axis cs:127,-0.04) -- (axis cs:127,1.04);
  \input{figures/fig_curves_b}
\end{axis}
\draw[black!50, densely dotted, line width=0.45pt]
  ([yshift=3.5pt]nesc-ring) -- ([yshift=3pt]nesc-cost)
  ([yshift=3.5pt]mpm-ring) -- ([yshift=3pt]mpm-cost);
\draw[-{Stealth[length=4pt,width=3.5pt]}, black!80, line width=0.55pt]
  ([yshift=3pt]mpm-cost) --
  node[above=1pt, font=\scriptsize\bfseries, inner sep=0pt]
    {60$\times$ fewer GPU-h}
  ([yshift=3pt]nesc-cost);
\end{tikzpicture}
    \caption{Validation in MPM against policy-training GPU-hours. (a) Episode return: the
    total reward of one 6\,s episode, averaged over 48 episodes. (b) Fall rate over the same 48
    episodes.
    Lines and bands show the mean and range across three runs. Rings mark the reported
    checkpoints.}
    \label{fig:curves}
\end{figure}

In full-MPM validation, \ours{} reaches the same episode return $30$--$45\times$ faster in
GPU-hours than moving-patch MPM (Figure~\ref{fig:curves}). \ours{} policies plateau within
$1.3$--$2.0$ GPU-hours, whereas MPM policies still fall in every validation episode through
10 GPU-hours and take about 58 GPU-hours to reach comparable return.

This speedup comes directly from simulation throughput. Moving-patch MPM advances 22,500
particles for every robot, whereas \ours{} evaluates two small networks, so a GPU runs
$32\times$ more robots and each step costs less. On one GB300 GPU, \ours{} steps
\textbf{about \boldmath$180\times$ faster} than moving-patch MPM ($\approx 50{,}000$ control steps/s across
8,192 robots versus 282 steps/s across 256 robots per GPU). A policy that needs 120 GPU-hours in MPM therefore trains in 2, even though it collects
$3.3\times$ more experience during training (330 versus 100
million control steps). At that cost, rewards and terrains can be revised and a policy
retrained within hours, as is routine in rigid-body RL.
These times exclude data generation and sand-model fitting. Training \ours{}
takes about 2 GPU-hours on one GB300, amortized across all downstream policies.

\section{Ongoing Work: Transfer to Hardware}
\label{sec:hardware}

As an initial real-world test of our hypothesis, we deployed a \ours{}-trained policy
zero-shot on a physical Unitree G1 walking on a tilting sand bed (Figure~\ref{fig:real}).
On level sand, a $10^\circ$ incline, and an out-of-distribution $20^\circ$ incline, the robot walked back and forth and turned for
over two minutes without falling, with a safety line attached. These trials are qualitative.
We have not yet measured speed tracking, sinkage, safety-line loads, or the physical sand
properties.

\section{Limitations}
\label{sec:limitations}

\textit{Scope of evaluation.} Our simulation study covers a single MPM solver and one set of
sand parameters, with quantitative Unitree G1 evaluations restricted to 6\,s episodes on
controlled terrains up to $10^\circ$. Steeper inclines, highly irregular natural terrains
such as beaches, and quantitative hardware evaluation beyond our three qualitative trials
(Section~\ref{sec:hardware}) remain to be tested. The walking comparison uses three training seeds per
simulator, which is a small sample, and we plan to add more.

\textit{Model and policy limitations.} Because the learned directional limits need not
bound a convex set, six Frank--Wolfe iterations may not find the global
minimizer of Equation~\eqref{eq:solve}, though no update increases kinetic
energy. On standing commands in the MPM tray, policies from both simulators step in place.
Finally, architecture ablations remain future work.

\section{Conclusion}

Our force-prediction and locomotion-transfer results support our central hypothesis that a
deforming elevation map, intruding-body geometry, and recent motion history provide enough
information to replace explicit particles when training humanoid walking policies on sand. The resulting
surrogate delivers \textbf{orders-of-magnitude faster simulation}, trains walking policies that
transfer zero-shot across flat, sloped, and unseen uneven full-MPM terrains, and shows
initial zero-shot transfer to real sand on a physical Unitree G1
(Section~\ref{sec:hardware}). Generalizing across diverse granular materials and completing
quantitative hardware evaluation are our immediate next steps.

\bibliographystyle{unsrtnat}
\bibliography{refs}

\end{document}